\documentclass[letterpaper]{article} % DO NOT CHANGE THIS
\usepackage{aaai2027}  % DO NOT CHANGE THIS
\usepackage[hyphens]{url}  % DO NOT CHANGE THIS
\usepackage{graphicx} % DO NOT CHANGE THIS
\usepackage{natbib}  % DO NOT CHANGE THIS AND DO NOT ADD ANY OPTIONS TO IT
\usepackage{caption} % DO NOT CHANGE THIS AND DO NOT ADD ANY OPTIONS TO IT
\usepackage{algorithm}
\usepackage{algorithmic}

\usepackage{newfloat}
\usepackage{listings}
\DeclareCaptionStyle{ruled}{labelfont=normalfont,labelsep=colon,strut=off} % DO NOT CHANGE THIS
\floatstyle{ruled}
\newfloat{listing}{tb}{lst}{}
\floatname{listing}{Listing}

\usepackage{booktabs}
\usepackage{amsmath}
\usepackage{amssymb}

\title{ NutriMind: Personalized Dietary Analysis via Multimodal LLMs Grounded by Quantitative Nutrition Estimates }
\author{
    Fayuan Leng\equalcontrib\textsuperscript{\rm 1},
    Dongjian Yu\equalcontrib\textsuperscript{\rm 2},
    Weiqing Min\textsuperscript{\rm 3, \rm 4},
    Xin Jin\textsuperscript{\rm 1}\corresponding,
    Qian Jiang\textsuperscript{\rm 1},
    Shuqiang Jiang\textsuperscript{\rm 3, \rm 4}
}

\affiliations{
    \textsuperscript{\rm 1}School of Software,  Engineering Research Center of Cyberspace, Yunnan University, Kunming 650000, China\\
    \textsuperscript{\rm 2}College of Computer Science, Sichuan University, China\\
    \textsuperscript{\rm 3}Institute of Computing Technology, Chinese Academy
of Sciences, Beijing 100190, China\\
    \textsuperscript{\rm 4}University of Chinese
 Academy of Sciences, Beijing 100049, China\\
 xinjin@ynu.edu.cn
}

\begin{document}

\maketitle

\begin{abstract}

Personalized dietary analysis requires accurate nutrition estimation together with consideration of individual needs and goals. Recent advances in multimodal language models have shown promise in supporting this task, but they still struggle to estimate food portions accurately when high precision is required. This limitation can lead to inaccurate nutrient estimates and leave the resulting reports without a reliable quantitative basis. To address these limitations, we propose NutriMind as a structured and evidence-driven framework that generates personalized dietary analysis grounded by quantitative nutrition estimates and user profile information. First, we propose a Visual Nutrition Estimator (VNE) based on food appearance and estimated depth. It incorporates a Channel-Decoupled Hybrid Fusion (CDHF) module to progressively fuse appearance and geometric cues for more accurate nutrition estimation. Second, the food image and predicted food mass jointly guide a Food-Domain-Adapted (FDA) multimodal language model to perform fine-grained ingredient identification and portion estimation. Finally, user profile information, estimated nutrient values, and ingredient portions are combined to generate personalized dietary analysis covering nutritional assessment, suitability for the user, and recommendations. Experiments on Nutrition5k demonstrate that NutriMind achieves competitive performance in nutrient and portion estimation, while evaluations by nutrition experts support the reliability and personalization of the generated dietary analyses. Our code is available at
 \url{https://github.com/leng-fayuan/NutriMind}.
\end{abstract}

% \begin{links}
%     \link{Code}{https://github.com/leng-fayuan/NutriMind}
% \end{links}

\section{Introduction}
% Dietary choices play an important role in everyday life, as
% individuals make meal-by-meal decisions in light of their nutritional
% needs, dietary preferences, and personal goals. 
% Personalized dietary analysis can support these decisions by interpreting meal-specific nutritional information in the context of the individual user. 
% In routine settings, however, dietary assessment often relies on detailed
% manual records or provides only generic nutritional summaries,
% limiting timely and user-specific interpretation. Because images of
% meals can be conveniently captured in daily life, using a meal image
% as input offers a practical means of providing meal-specific dietary
% support with limited user effort
% \citep{subhi2019vision,driggin2022nutrition}.

% \noindent\textbf{Case Study.}

Personalized nutritional assessment is crucial for providing dietary guidance tailored to individual health conditions, nutritional needs, and personal goals \cite{subhi2019vision,berry2020human}. It aims to translate the nutritional characteristics of a meal into individualized and actionable dietary guidance \cite{ driggin2022nutrition,zeevi2015personalized}.
Effective personalized nutritional assessment can substantially improve the relevance and practical value of dietary guidance, providing important support for chronic disease management, weight control, and the development of healthy lifestyles \cite{yan2025dietai24}. However, its widespread adoption in daily-life settings remains constrained by both efficiency and cost.
Conventional personalized nutritional assessment typically relies on manual dietary records, food weighing, or professional evaluation by dietitians \cite{bermingham2024effects}.
These procedures are often labor-intensive, time-consuming, and costly, while also being susceptible to subjective reporting biases, making them difficult to sustain for long-term and high-frequency dietary management \cite{yang2024chatdiet}.
\begin{figure}[t]
    \centering
    \includegraphics[width=\columnwidth]{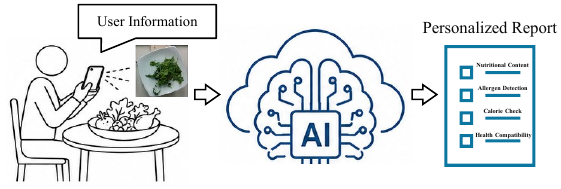}
    \caption{Simplified illustration of NutriMind. Given a food image
    and user profile information, the framework generates a personalized
    dietary analysis grounded in quantitative nutrition estimates.}
    \label{fig1}
\end{figure}

With the rapid advancement of large language models (LLMs), automated personalized nutritional assessment has demonstrated substantial application potential \citep{bai2023qwenvl,li2023blip}. Benefiting from large-scale vision–language pretraining, general-purpose LLMs exhibit strong capabilities in image understanding, cross-modal reasoning, and natural language generation \citep{wang2024cogvlmvisualexpertpretrained,NEURIPS2023_9a6a435e}. They can recognize the primary food content in an image and generate corresponding dietary interpretations and recommendations based on textual instructions. Compared with conventional assessment approaches that rely heavily on manual dietary recording and professional evaluation by dietitians, these models provide a promising technical pathway toward reducing the cost of nutritional analysis and improving the efficiency and accessibility of daily dietary management.

In the food domain, researchers have further adapted general-purpose large models to food and nutrition scenarios through domain-specific pretraining, instruction tuning, knowledge enhancement, and multitask learning. For example, FoodGPT and FoodSky incorporate food-domain corpora and structured knowledge to strengthen model expertise in tasks such as food safety analysis, culinary knowledge understanding, and nutritional question answering \citep{qi2023foodgpt,zhou2025foodsky}. Furthermore, FoodLMM and RoDE integrate visual perception with language reasoning to jointly address multiple tasks, including food recognition, ingredient analysis, recipe generation, and nutritional estimation \citep{yin2025foodlmm,jiao2026rode}. These studies have achieved promising performance across a range of food understanding tasks, demonstrating the potential of domain-specific large models to integrate food knowledge, capture fine-grained food semantics, and generate professional analyses.

Despite these advances, existing food-domain large models still struggle to achieve accurate personalized nutritional assessment. Since food mass and ingredient portions cannot be reliably inferred from images alone, their calorie and nutrient estimates often lack precise quantitative grounding, which may reduce the reliability of subsequent dietary recommendations. Meanwhile, existing nutrition estimation methods typically provide only numerical predictions of calories and nutrients, without accounting for ingredient composition and portion information or relating these estimates to the user's individual needs and goals. As a result, they cannot readily translate quantitative nutrition estimates into reliable personalized dietary analyses.

% Meanwhile, existing nutrition estimation methods typically provide only numerical predictions of calories and nutrients, without jointly considering ingredient composition, portion information, and user-specific needs. As a result, they cannot readily translate quantitative nutritional estimates into reliable and targeted personalized dietary analyses.

To address this challenge, we present NutriMind, a structured and
evidence-driven framework for personalized dietary analysis from a
single RGB image of a meal and user profile information, as shown in Fig.~\ref{fig1}. The framework
proceeds through three connected stages. First, the Visual Nutrition
Estimator (VNE) predicts calories, food mass, fat, carbohydrates, and
protein in parallel, using the proposed Channel-Decoupled Hybrid Fusion
(CDHF) module to fuse RGB and estimated depth features in a
stage-dependent manner for more accurate nutrition estimation. Next,
Qwen3-VL-8B-Instruct is adapted to the food domain using
parameter-efficient LoRA. The resulting food-domain-adapted multimodal
language model (FDA-MLLM) is used in two successive steps: guided by
the meal image and VNE-predicted food mass, it first generates a
structured ingredient and portion representation and then combines
this representation with the five nutrition estimates and user profile
information to generate the final personalized dietary analysis.
% Figure~\ref{fig1} illustrates the simplified user workflow of
% NutriMind, in which a user provides a meal image and user profile
% information to receive a personalized dietary analysis report.
% Figure~\ref{fig:case_study} illustrates a representative output of
% NutriMind. Rather than presenting the quantitative nutrition estimates
% in isolation, the framework interprets the estimated meal information
% together with user profile information to assess the meal's suitability
% for the user and provide next-meal recommendations.

The main contributions of this work are summarized as follows:
\begin{itemize}
    \item We propose NutriMind, an evidence-driven framework that generates personalized dietary analyses from a single RGB food image and user profile, grounded in meal-level nutrition estimates and ingredient portions.

    \item We introduce a CDHF-based visual nutrition estimator that fuses RGB and estimated depth for joint nutrition prediction, together with a LoRA-adapted FDA-MLLM for ingredient portion estimation and personalized dietary analysis.

    \item Evaluations on Nutrition5k demonstrate effective nutrition, ingredient, and portion estimation, while expert assessments support the reliability and personalization of the generated dietary analyses.

\end{itemize}

% \begin{figure*}[]
%     \centerline{\includegraphics[width=1\linewidth]{AAAI2027/Figures/figure1.png}}
% \caption{The overall framework of the proposed method, which consists of three stages: visual nutrition estimation, ingredient and portion analysis, and personalized nutrition report generation.}
%     \label{framework}
% \end{figure*}

% \begin{figure*}[t]
%     \centering
%     \includegraphics[width=0.93\linewidth]{AAAI2027/Figures/overview.pdf}
%     \caption{Overview of NutriMind, which integrates visual nutrition
%     estimation, ingredient identification and portion estimation, and
%     personalized dietary analysis generation.}
%     \label{framework}
% \end{figure*}

\begin{figure*}[t]
    \centering
    \includegraphics[width=1\linewidth]{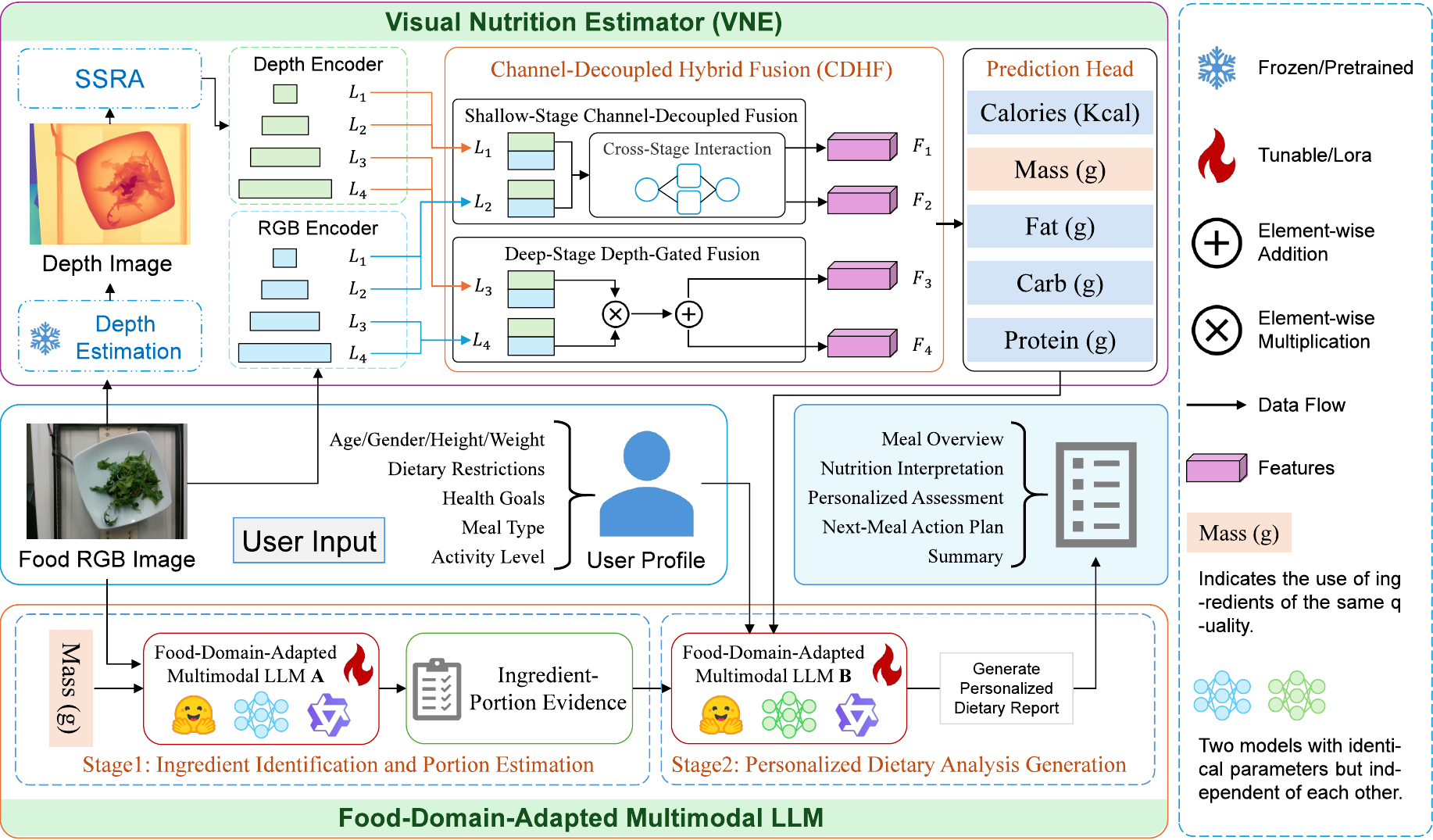}
    \caption{Overview of NutriMind for personalized dietary analysis grounded by quantitative nutrition estimates.}
    \label{framework}
\end{figure*}

\section{Related Work}

\subsection{Vision-Based Food Nutrition Estimation}
\label{subsec:vision_nutrition}

Food computing encompasses tasks such as text-driven 3D food
generation \citep{11230236} and nutrition estimation. Vision-based food nutrition estimation aims to predict food mass,
calories, and macronutrients from meal images. Early methods combined
food recognition with reference objects, multiple views, or geometric
reconstruction for portion estimation, but required additional
acquisition procedures
\citep{meyers2015im2calories,rhyner2016carbohydrate}.
Nutrition5k subsequently provided RGB images, depth observations,
ingredient weights, and measured nutritional annotations, establishing
an important benchmark for end-to-end nutrition estimation
\citep{thames2021nutrition5k}. Subsequent studies have used sensor-acquired depth to complement food appearance through progressive RGB--D fusion, transformer-based
multi-scale modeling, bidirectional feature pyramids, and
physical-feature decomposition
\citep{SHAO2023136309,kwan2025nutrition,ma2025food,
qiao2026depth}. Ingredient guidance, vision--language contrastive
learning, visual--ingredient fusion, multitask learning, and
task-specific prediction have also been explored to enrich
nutrition-related representations
\citep{feng2024ingredient,feng2025rgb,hou2025dsdgf,
keller2024nutritionverse,yu2025spatial,
zhang2025ingredients,qi2025advancing}. To reduce dependence on dedicated depth sensors, monocular methods infer geometric information from a single RGB image. DPF-Nutrition
predicts and fuses depth features for nutrition estimation, whereas
OmniFood8K adapts predicted depth and hierarchically integrates it with
RGB features for multitask prediction
\citep{han2023dpf,yu2026omnifood8k}. These studies demonstrate the value of estimated geometry for single-image nutrition estimation, but mainly focus on quantitative prediction and provide limited interpretation of the resulting estimates in light of individual nutritional needs. In contrast, our work introduces CDHF for more accurate quantitative nutrition estimation and uses the resulting estimates as a reliable basis for subsequent ingredient identification and portion estimation.

\subsection{Multimodal LLMs for Food and Nutrition}
\label{subsec:mllm_nutrition}

% Multimodal large language models (MLLMs) combine visual understanding with instruction following and natural-language generation. LLaVA introduced visual instruction tuning to connect a vision encoder with a large language model \citep{liu2023llava}. The Qwen-VL series has evolved from visual understanding and grounding in Qwen-VL to dynamic-resolution perception in Qwen2-VL and stronger multimodal reasoning in Qwen3-VL \citep{bai2023qwenvl,wang2024qwen2vl,bai2025qwen3}. LoRA enables parameter-efficient adaptation through trainable low-rank updates while retaining the pretrained model parameters \citep{hu2022lora}. Recent studies have evaluated general-purpose language and vision-language models for dietary assessment, ingredient recognition, and quantitative nutrition estimation \citep{lo2024dietary,dhaliwal2025nutribench,wang2026vlmcomparison}. These studies demonstrate useful food understanding and contextual interpretation, but also show that portion and nutrient estimates remain unreliable for complex meals.

Multimodal large language models (MLLMs) combine visual understanding
with instruction following and natural-language generation. LLaVA
introduced visual instruction tuning, while the Qwen-VL series
progressively advanced visual grounding, dynamic-resolution
perception, and multimodal reasoning
\citep{liu2023llava,bai2023qwenvl,wang2024qwen2vl,bai2025qwen3}.
LoRA enables parameter-efficient adaptation through trainable
low-rank updates while retaining the pretrained model parameters
\citep{hu2022lora}. Recent studies have evaluated general-purpose LLMs and MLLMs for
dietary assessment, ingredient recognition, and quantitative nutrition
estimation, revealing useful food understanding but limited reliability
in portion and nutrient estimation for complex meals
\citep{lo2024dietary,dhaliwal2025nutribench,
wang2026vlmcomparison}. To improve domain-specific performance,
food-oriented methods have explored task-specific adaptation and
structured analysis: CalorieLLaVA fine-tunes an MLLM for calorie
estimation, a nutritionist-inspired approach decomposes food-image
analysis into ingredient and portion estimation followed by nutrition
estimation, and FoodLMM uses food-domain instruction tuning for
multiple food understanding tasks
\citep{tanabe2024caloriellava,
khlaisamniang2025decomposing,yin2025foodlmm}.
DietAI24 and ChatDiet further incorporate external nutrition knowledge
or user information for dietary analysis and personalized
recommendation
\citep{yan2025dietai24,yang2024chatdiet}. Overall, MLLMs enable flexible food understanding and dietary interpretation, but can remain unreliable for precise quantitative nutrition estimation. Our work addresses this limitation by grounding a food-domain-adapted MLLM with quantitative nutrition estimates and using user profile information to generate personalized dietary
analysis.

\section{Methods}
\label{sec:methods}

\subsection{Overview}
\label{subsec:overview}

Given a food image $I$ and user profile information $U$, NutriMind
generates a structured personalized dietary analysis in three stages.
First, the Visual Nutrition Estimator (VNE) derives an estimated
relative depth representation $D$ from $I$ and uses the proposed
Channel-Decoupled Hybrid Fusion (CDHF) module to predict:
\begin{equation}
\widehat{\mathbf{y}}
=
f_{\theta}(I,D),
\label{eq:vne_overview}
\end{equation}
where $\widehat{\mathbf{y}}$ contains the predicted calories, food mass,
fat, carbohydrates, and protein. Second, the food image and predicted
food mass $\widehat{m}$ are provided to the food-domain-adapted
multimodal language model (FDA-MLLM), which generates the ingredient
and portion representation
$\widehat{\mathcal{A}}
=
[(\widehat{a}_{j},\widehat{m}_{j})]_{j=1}^{\widehat{J}}$.
% Third, the same FDA-MLLM uses
% $\widehat{\mathbf{y}}$, $\widehat{\mathcal{A}}$, and $U$ through a
% text-only request to generate the personalized dietary analysis
% $\widehat{\mathcal{R}}$. The VNE and FDA-MLLM are trained separately.
% The complete pipeline is illustrated in Fig.~\ref{framework}.
Third, a separate inference call to the same FDA-MLLM checkpoint takes
$\widehat{\mathbf{y}}$, $\widehat{\mathcal{A}}$, and $U$ as input to
generate the personalized dietary analysis
$\widehat{\mathcal{R}}$. The VNE and FDA-MLLM are trained separately. The pipeline is illustrated in Fig.~\ref{framework}.

% \begin{figure*}[t]
% \centering
% \fbox{\parbox[c][2.05in][c]{0.95\textwidth}{\centering
% \textbf{Placeholder for the NutriMind overview.}\\[4pt]
% The final figure should show: RGB input $\rightarrow$ monocular depth generation $\rightarrow$ VNE with CDHF $\rightarrow$ five quantitative outputs; stage-one image-and-mass-conditioned ingredient/portion generation; and stage-two text-only personalized dietary analysis using the same LoRA-adapted MLLM and user profile information.}}
% \caption{Overview of NutriMind. A single RGB image is used to generate an estimated depth representation and five meal-level nutrition values. The predicted mass grounds ingredient and portion estimation, after which the quantitative evidence and user profile are used to generate a personalized dietary analysis.}
% \label{fig:overview}
% \end{figure*}

% \begin{figure}[t]
% \centering
% \fbox{\parbox[c][2.05in][c]{0.92\columnwidth}{\centering
% \textbf{Placeholder for the CDHF architecture.}\\[4pt]
% The final figure should show the shallow aligned/unaligned channel split, bidirectional channel-and-spatial rectification, depth-guided gating, $3\times3$ restoration, and the deep residual depth gate at stages 3--4.}}
% \caption{Channel-Decoupled Hybrid Fusion. Shallow stages combine aligned rectification with an unaligned depth-gated branch, whereas deep stages use residual depth-guided semantic modulation.}
% \label{fig:cdhf}
% \end{figure}

\begin{figure}[t]
\centering
\includegraphics[width=\columnwidth]{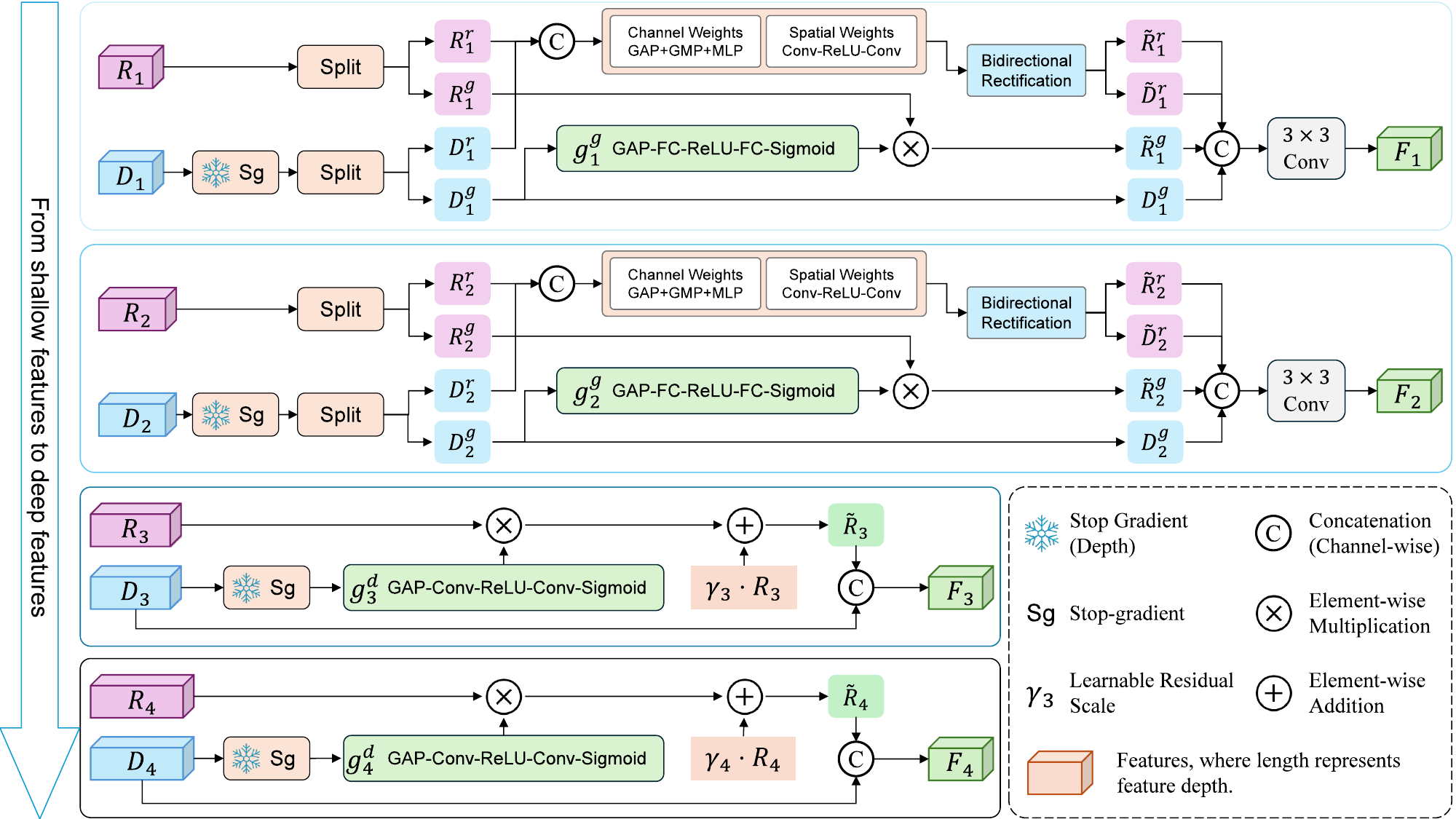}
\caption{Architecture of the proposed CDHF module. Stages 1--2 combine bidirectional cross-modal rectification with depth-guided gating, whereas stages 3--4 use depth-guided RGB gating with a learnable RGB
residual pathway.}
\label{fig:cdhf}
\end{figure}

\subsection{Visual Nutrition Estimator}
\label{subsec:visual_estimation}

The Visual Nutrition Estimator (VNE) provides the quantitative
nutrition estimates used in the subsequent personalized dietary
analysis. 
% Given a single RGB food image, Depth Anything
% V2~\citep{yang2024depthanythingv2} generates an estimated relative
% depth representation. Following OmniFood8K~\citep{yu2026omnifood8k},
% a Scale-Shift Residual Adapter (SSRA) applies learnable scale-shift
% correction and local residual refinement before depth feature
% extraction. Modality-specific encoders then extract appearance and
% geometric features at four stages from the RGB image and the adapted
% depth representation, respectively. After stage-specific feature
% projection, the corresponding RGB and depth features are fused by the
% proposed CDHF module. Five task-specific regression heads use the
% resulting multi-level representations to estimate calories, food mass,
% fat, carbohydrates, and protein in parallel.
% The VNE takes a single RGB image as the external visual input. 
Given an RGB food image, we first employ a pretrained monocular depth estimation model to generate an initial depth map.
The RGB and depth branches use a Swin Transformer and ConvNeXt, respectively, to extract four stages of hierarchical features. RGB features are projected to the corresponding depth-channel dimensions before fusion. The proposed CDHF module operates at all four stages, while five separate multi-scale prediction heads independently regress calories, mass, fat, carbohydrate, and protein. The prediction tasks are parallel, the nutrient estimates are not derived from the predicted mass.

\subsubsection{Channel-Decoupled Hybrid Fusion.}

RGB features encode food appearance, whereas estimated depth features
provide complementary boundary and spatial layout cues. The baseline
framework applies the same frequency-domain fusion rule to all channels
at the first two stages and uses direct concatenation at the deeper
stages. Consequently, it neither distinguishes
channel-specific interaction patterns at shallow stages nor explicitly
uses depth cues to recalibrate high-level RGB features. CDHF uses stage-dependent RGB--depth interactions, as illustrated in Fig.~\ref{fig:cdhf}.
% At the first two stages, it separates bidirectional cross-modal rectification from unidirectional depth-guided gating through channel splitting. At the third and fourth stages, it applies a depth-guided channel gate to the full RGB representation together with a learnable RGB residual pathway.
Let $\mathbf{R}_{l}$ and $\mathbf{D}_{l}$ denote the channel-compatible
RGB and depth features at fusion stage $l$, respectively.

\paragraph{Shallow Channel-Decoupled Fusion.}
For $l\in\{1,2\}$, CDHF prevents gradients from the shallow fusion
branch from updating the depth encoder and evenly splits both
modalities along the channel dimension:
\begin{equation}
\begin{aligned}
\overline{\mathbf{D}}_{l}
&=
\operatorname{sg}\!\left(\mathbf{D}_{l}\right),\\
\left(
\mathbf{R}_{l}^{r},
\mathbf{R}_{l}^{g}
\right)
&=
\operatorname{Split}_{c}\!\left(\mathbf{R}_{l}\right),\\
\left(
\mathbf{D}_{l}^{r},
\mathbf{D}_{l}^{g}
\right)
&=
\operatorname{Split}_{c}\!\left(\overline{\mathbf{D}}_{l}\right),
\end{aligned}
\qquad
l\in\{1,2\}.
\label{eq:cdhf_split}
\end{equation}
Here, $\operatorname{sg}(\cdot)$ denotes stop-gradient, while
superscripts $r$ and $g$ denote the rectification and depth-guided
gating subsets, respectively.

For cross-modal rectification, we define
$\mathbf{Z}_{l}^{r}
=
[\mathbf{R}_{l}^{r},\mathbf{D}_{l}^{r}]$
and
$\mathbf{p}_{l}^{r}
=
[\operatorname{GAP}(\mathbf{Z}_{l}^{r}),
\operatorname{GMP}(\mathbf{Z}_{l}^{r})]$.
Following cross-modal feature
rectification~\citep{zhang2023cmx}, channel and spatial weights for
both interaction directions are generated as:
\begin{equation*}
\begin{aligned}
\left(
\boldsymbol{\omega}_{r\rightarrow d,l}^{c},
\boldsymbol{\omega}_{d\rightarrow r,l}^{c}
\right)
&=
\operatorname{Split}_{2}\!\left(
\sigma\!\left(
\mathcal{M}_{l}^{c}
\!\left(
\mathbf{p}_{l}^{r}
\right)
\right)
\right),\\
\left(
\boldsymbol{\Omega}_{r\rightarrow d,l}^{s},
\boldsymbol{\Omega}_{d\rightarrow r,l}^{s}
\right)
&=
\operatorname{Split}_{2}\!\left(
\sigma\!\left(
\mathcal{M}_{l}^{s}
\!\left(
\mathbf{Z}_{l}^{r}
\right)
\right)
\right).
\end{aligned}
\end{equation*}
Here, $\mathcal{M}_{l}^{c}$ and $\mathcal{M}_{l}^{s}$ denote learnable
transformations before the final sigmoid activation. The resulting
weights perform bidirectional residual rectification:
\begin{equation}
\begin{aligned}
\widetilde{\mathbf{R}}_{l}^{r}
&=
\mathbf{R}_{l}^{r}
+
\left(
\lambda_{c}
\boldsymbol{\omega}_{d\rightarrow r,l}^{c}
+
\lambda_{s}
\boldsymbol{\Omega}_{d\rightarrow r,l}^{s}
\right)
\odot
\mathbf{D}_{l}^{r},\\
\widetilde{\mathbf{D}}_{l}^{r}
&=
\mathbf{D}_{l}^{r}
+
\left(
\lambda_{c}
\boldsymbol{\omega}_{r\rightarrow d,l}^{c}
+
\lambda_{s}
\boldsymbol{\Omega}_{r\rightarrow d,l}^{s}
\right)
\odot
\mathbf{R}_{l}^{r}.
\end{aligned}
\label{eq:cdhf_rectification}
\end{equation}
The coefficients $\lambda_{c}$ and $\lambda_{s}$ balance channel-level
and spatial-level rectification, respectively, and $\odot$ denotes
element-wise multiplication.

For the remaining channels, CDHF uses the depth subset to generate a
channel gate for the corresponding RGB subset:
\begin{equation}
\begin{aligned}
\mathbf{g}_{l}^{g}
&=
\sigma\!\left(
\mathbf{W}_{l,2}^{g}
\,
\delta\!\left(
\mathbf{W}_{l,1}^{g}
\,
\operatorname{GAP}\!\left(
\mathbf{D}_{l}^{g}
\right)
\right)
\right),\\
\widetilde{\mathbf{R}}_{l}^{g}
&=
\mathbf{R}_{l}^{g}
\odot
\mathbf{g}_{l}^{g},\\
\mathbf{F}_{l}
&=
\operatorname{Conv}_{3\times3,l}^{f}\!\left(
\left[
\widetilde{\mathbf{R}}_{l}^{r},
\widetilde{\mathbf{D}}_{l}^{r},
\widetilde{\mathbf{R}}_{l}^{g},
\mathbf{D}_{l}^{g}
\right]
\right),
\end{aligned}
\qquad
l\in\{1,2\}.
\label{eq:cdhf_shallow}
\end{equation}
Here, $\delta(\cdot)$ denotes ReLU. The concatenated rectified and gated
features are projected to produce the shallow fused representation
$\mathbf{F}_{l}$.

\paragraph{Deep Depth-Guided Fusion.}
At the third and fourth stages, CDHF avoids bidirectional rectification
of the full high-level RGB representation. Instead, the detached depth
feature generates an RGB channel gate, while a learnable residual term
provides an additional trainable RGB pathway:
\begin{equation}
\begin{aligned}
\mathbf{g}_{l}^{d}
&=
\sigma\!\left(
\mathbf{W}_{l,2}^{d}
\,
\delta\!\left(
\mathbf{W}_{l,1}^{d}
\,
\operatorname{GAP}\!\left(
\operatorname{sg}\!\left(
\mathbf{D}_{l}
\right)
\right)
\right)
\right),\\
\widetilde{\mathbf{R}}_{l}
&=
\mathbf{R}_{l}
\odot
\mathbf{g}_{l}^{d}
+
\boldsymbol{\gamma}_{l}
\odot
\mathbf{R}_{l},\\
\mathbf{F}_{l}
&=
\left[
\widetilde{\mathbf{R}}_{l},
\mathbf{D}_{l}
\right],
\end{aligned}
\qquad
l\in\{3,4\}.
\label{eq:cdhf_deep}
\end{equation}
The channel-wise coefficient $\boldsymbol{\gamma}_{l}$ is initialized
to zero. Stop-gradient is used only to generate the gate, while the
depth feature concatenated into $\mathbf{F}_{l}$ retains gradient flow.
The four fused representations
$\{\mathbf{F}_{l}\}_{l=1}^{4}$
are provided to the five task-specific regression heads.

% \paragraph{Training objective.}
% For each nutrition target $t\in\mathcal{T}$, where $\mathcal{T}$
% indexes calories, food mass, fat, carbohydrates, and protein, we
% compute the target-normalized absolute error over a mini-batch of $B$
% samples:
% %
% \begin{equation}
% \mathcal{L}_{t}
% =
% \frac{
% \sum_{i=1}^{B}
% \left|
% \widehat{y}_{i,t}-y_{i,t}
% \right|
% }{
% \sum_{i=1}^{B} y_{i,t}
% }.
% \label{eq:vne_task_loss}
% \end{equation}
% %
% The five regression tasks are jointly optimized using
% %
% \begin{equation}
% \mathcal{L}_{\mathrm{VNE}}
% =
% \sum_{t\in\mathcal{T}}
% r_{t}(e)\,k_{t}\,\mathcal{L}_{t},
% \label{eq:vne_objective}
% \end{equation}
% %
% where $k_{t}$ is a dynamically updated task weight normalized across
% the five targets, and $r_{t}(e)$ is an epoch-dependent multiplier that
% adjusts the relative emphasis of task $t$ during training. The update
% schedule and corresponding coefficient settings are reported in the
% implementation details.

\paragraph{Training Objective.}
For each nutrition target $t\in\mathcal{T}$, where $\mathcal{T}$
indexes calories, food mass, fat, carbohydrates, and protein, we
compute the target-normalized absolute error over a mini-batch of
$B$ samples:
\begin{equation}
\mathcal{L}_{t}
=
\frac{
\sum_{i=1}^{B}
\left|
\widehat{y}_{i,t}-y_{i,t}
\right|
}{
\sum_{i=1}^{B} y_{i,t}
}.
\label{eq:vne_task_loss}
\end{equation}
The five regression tasks are jointly optimized using:
\begin{equation}
\mathcal{L}_{\mathrm{VNE}}
=
\sum_{t\in\mathcal{T}}
r_{t}(e)\,k_{t}\,\mathcal{L}_{t},
\label{eq:vne_objective}
\end{equation}
where $k_t$ is a normalized dynamic task weight and
$r_t(e)$ is an epoch-dependent reweighting factor used to
balance the five prediction tasks during training.

\subsection{Food-Domain-Adapted MLLM}
\label{subsec:fda_mllm}

Beyond the five VNE predictions, personalized dietary analysis requires
ingredient identification and portion estimation. We therefore adapt
Qwen3-VL-8B-Instruct~\citep{bai2025qwen3} to identify ingredients
and estimate their portions conditioned on the supplied total food
mass. The resulting food-domain-adapted multimodal language model
(FDA-MLLM) maps a food image and total food mass to a structured list
of ingredient names and estimated portions.

\paragraph{Food-Domain Supervision.}
For each Nutrition5k training example, the model input consists of an
RGB food image $I$ and an instruction
$P_{\mathrm{ing}}(m^{*})$ for ingredient identification and portion
estimation, where $m^{*}$ denotes the ground-truth total food mass. The
assistant target is a JSON array containing the annotated ingredient
names and their corresponding masses:
\begin{equation}
\mathcal{A}^{*}
=
\left[
\left(a_{j}^{*},m_{j}^{*}\right)
\right]_{j=1}^{J}.
\label{eq:fda_target}
\end{equation}
Here, $a_{j}^{*}$ and $m_{j}^{*}$ denote the annotated name and mass in
grams of ingredient $j$, respectively. Ingredient annotations appear
only in the assistant target and are not included in the model input.
Each JSON element contains the fields name and
weight.

The instruction asks the model to identify visible ingredients and to
infer occluded ingredients, sauces, oils, or seasonings only when they
are supported by the image context and common recipe patterns. It
requires concise ingredient names, non-negative masses, and a valid
JSON array. The supplied total food mass is embedded in the instruction to condition the overall scale of ingredient-level portion estimates.
% \textcolor{red}{The sum of ingredient masses is encouraged to remain close
% to the supplied total food mass but is not constrained to be exactly
% equal to it.}

\paragraph{Quantized Low-Rank Adaptation.}
We perform parameter-efficient adaptation using 4-bit quantized
LoRA~\citep{hu2022lora,dettmers2023qlora}. With the frozen base model
loaded in 4-bit form, the low-rank adaptation of a pretrained linear
transformation is written as:
\begin{equation}
W_{\mathrm{eff}}
=
W_{0}
+
\Delta W,
\qquad
\Delta W
=
\frac{\alpha}{r}VU,
\label{eq:fda_lora}
\end{equation}
where
$U\in\mathbb{R}^{r\times d_{\mathrm{in}}}$ and
$V\in\mathbb{R}^{d_{\mathrm{out}}\times r}$ are trainable low-rank
matrices, $r$ is the adaptation rank, and $\alpha$ controls the update
scale. LoRA parameters are optimized for all linear layers of the
language model, while the vision encoder and multimodal aligner remain
frozen. The quantization and adaptation hyperparameters are provided in
the implementation details.

Let
$\mathbf{y}^{*}=(y_{1}^{*},\ldots,y_{T}^{*})$
denote the tokenized assistant target obtained from
$\mathcal{A}^{*}$, and let
$\mathbf{c}^{*}=(I,P_{\mathrm{ing}}(m^{*}))$
denote the multimodal conditioning input. The FDA-MLLM is trained with
the autoregressive supervised fine-tuning objective:
\begin{equation}
\mathcal{L}_{\mathrm{FDA}}
=
-\frac{1}{T}
\sum_{t=1}^{T}
\log
p_{\theta_{0},\Delta\theta}
\left(
y_{t}^{*}
\mid
\mathbf{c}^{*},
\mathbf{y}_{<t}^{*}
\right),
\label{eq:fda_sft_loss}
\end{equation}
where $T$ is the number of supervised assistant-response tokens,
$\theta_{0}$ denotes the frozen pretrained parameters, and
$\Delta\theta$ denotes the trainable LoRA parameters. This objective
supervises ingredient identification, portion estimation, and
structured JSON generation.

\paragraph{Ingredient Identification and Portion Estimation.}
At inference time, the ground-truth food mass used during supervised
adaptation is replaced by the VNE prediction $\widehat{m}$. The
ingredient and portion representation is obtained as:
\begin{equation}
\widehat{\mathcal{A}}
=
\Pi\!\left(
h_{\theta_{0},\Delta\theta}
\left(
I,
P_{\mathrm{ing}}(\widehat{m})
\right)
\right),
\label{eq:fda_inference}
\end{equation}
where
$\widehat{\mathcal{A}}
=
[(\widehat{a}_{j},\widehat{m}_{j})]_{j=1}^{\widehat{J}}$
contains the predicted ingredient names and masses, and
$\Pi(\cdot)$ denotes output parsing and normalization. Because
$\widehat{m}$ is embedded in the instruction, it serves as soft
quantitative guidance rather than a hard equality constraint, no
post-hoc rescaling is applied to force
$\sum_{j}\widehat{m}_{j}=\widehat{m}$.

% \textcolor{red}{During parsing, ingredient names are normalized, duplicate names are
% merged by summing their predicted masses, and entries with empty names
% or non-positive masses are removed. The resulting representation
% $\widehat{\mathcal{A}}$ is used in the subsequent personalized dietary analysis stage.}
During parsing, ingredient names are normalized, duplicate entries are
merged by summing their predicted masses, and malformed records are
discarded. The resulting representation
$\widehat{\mathcal{A}}$ is used in the subsequent personalized dietary
analysis stage.

\begin{table*}[t]
\centering
% \caption{Comparison of nutrition estimation methods on
% Nutrition5k. PMAE (\%) is reported, and lower values are
% better. The best results among single-RGB methods are shown
% in bold.}

\begingroup
\small

\renewcommand{\arraystretch}{1.05} 
% \label{tab:vne_results}
\begin{tabular}{llcccccc}
\toprule
Input & Method & Calories & Mass & Fat & Carb. & Protein & Mean \\
\midrule
RGB images
& Google-Nutrition-rgb~\cite{thames2021nutrition5k}
& 26.1 & 18.8 & 34.2 & 31.9 & 29.5 & 28.1 \\

& Swin-Nutrition~\cite{foods11213429}
& 16.2 & 13.7 & 24.9 & 21.8 & 25.4 & 20.4 \\

& Portion-Nutrition~\cite{shao2023end}
& 15.8 & -- & -- & -- & -- & -- \\

& DPF-Nutrition~\cite{han2023dpf}
& 14.7 & 10.6 & 22.6 & 20.7 & 20.2 & 17.8 \\

& Coarse-to-Fine Nutrition~\cite{10246427}
& 24.1 & 19.4 & 36.0 & 32.1 & 33.5 & 29.0 \\
& RoDE~\cite{jiao2026rode}
& 52.4 & 38.4 & 67.1 & 47.8 & 53.9 & 51.9 \\

& OmniFood8K~\cite{yu2026omnifood8k}
& 14.1 & 10.2 & 21.0 & 18.9 & \textbf{18.4} & 16.5 \\
\midrule

RGB-D images
& CDINet~\cite{zhang2021cross}
& 21.1 & 20.4 & 37.1 & 37.1 & 32.8 & 29.7 \\

& TriTransNet~\cite{liu2021tritransnet}
& 22.1 & 20.1 & 37.5 & 34.8 & 38.0 & 30.5 \\

& Google-Nutrition-rgbd~\cite{thames2021nutrition5k}
& 18.8 & 18.9 & 18.1 & 23.8 & 20.9 & 20.1 \\

& DEFNet~\cite{zhou2022defnet}
& 32.7 & 34.2 & 48.9 & 40.3 & 43.8 & 39.9 \\

& Domain Adaptation~\cite{9874714}
& 16.8 & -- & -- & -- & -- & -- \\

& CMX~\cite{zhang2023cmx}
& 21.8 & 20.7 & 34.8 & 37.0 & 33.2 & 29.5 \\

& HINet~\cite{BI2023109194}
& 24.5 & 25.2 & 43.4 & 39.9 & 38.8 & 34.3 \\

& Deliver~\cite{zhang2023delivering}
& 29.5 & 25.9 & 48.3 & 47.7 & 46.1 & 39.5 \\

& RGB-D Net~\cite{SHAO2023136309}
& 15.0 & 10.8 & 23.5 & 22.4 & 21.0 & 18.5 \\

& IMIR-Net~\cite{nian2024ingredient}
& 14.5 & 10.4 & 21.8 & 20.4 & 20.0 & 17.4 \\

& FBFPN~\cite{ma2025food}
& 14.0 & 10.3 & 22.6 & 19.5 & 20.2 & 17.3 \\
\midrule

RGB images
& \textbf{Ours}
& \textbf{13.6}
& \textbf{9.8}
& \textbf{20.7}
& \textbf{18.8}
& 18.7
& \textbf{16.3} \\
\bottomrule
\end{tabular}

\endgroup
\caption{Comparison of nutrition estimation methods on
Nutrition5k. PMAE (\%) is reported, and lower values are
better. The best results among single-RGB methods are shown
in bold.}
\label{tab:vne_results}
\end{table*}

\subsection{Personalized Dietary Analysis Generation}
\label{subsec:personalized_analysis}

% We invoke the same FDA-MLLM checkpoint a second time to generate the
% personalized dietary analysis. This stage is text-only and does not
% receive the food image again.
We reuse the same fixed FDA-MLLM checkpoint through a separate
inference call to generate the personalized dietary analysis. This
stage does not receive the food image again. The generation context consists of the five VNE predictions, the ingredient and portion representation, and the previously provided user profile information:
\begin{equation}
\mathcal{Z}
=
\left(
\widehat{\mathbf{y}},
\widehat{\mathcal{A}},
U
\right),
\label{eq:report_evidence}
\end{equation}
where $\widehat{\mathbf{y}}$ contains the five VNE predictions,
$\widehat{\mathcal{A}}$ denotes the ingredient and portion
representation, and $U$ denotes the user profile information. Any
auxiliary reference values are deterministically derived from the same
context and are not additional user inputs or model predictions.

The report prompt organizes the generated analysis into five fields:
meal overview, nutrition interpretation, personalized assessment, action plan, and summary. The personalized assessment relates the estimated nutrition and ingredient composition to the user's goals, dietary preferences, activity information, allergies, restrictions, and other profile statements. The action plan provides concrete adjustments and next-meal recommendations rather than generic dietary advice. The generation process is expressed as:
\begin{equation}
\widehat{\mathcal{R}}
=
h_{\theta_{0},\Delta\theta}
\left(
P_{\mathrm{report}}(\mathcal{Z})
\right),
\label{eq:report_generation}
\end{equation}
where $h_{\theta_{0},\Delta\theta}$ denotes the same FDA-MLLM used for
ingredient identification and portion estimation, and
$P_{\mathrm{report}}(\mathcal{Z})$ denotes the report instruction
constructed from the generation context.

A rule-based validator checks the structural completeness of the
generated analysis and its consistency with the supplied nutrition
estimates, ingredient portions, and user profile. It also checks
compliance with allergies and dietary restrictions and flags
unsupported diagnoses or laboratory values. If an inconsistency is
detected, the same FDA-MLLM revises or regenerates the analysis through
a corrective prompt. This procedure improves consistency without using
external retrieval or a nutrition database.

\section{Experiments}
\subsection{Experimental Setup}

\paragraph{Dataset.}
All experiments are conducted on Nutrition5k
\citep{thames2021nutrition5k}. The VNE and the MLLM are
developed using the same underlying training and evaluation
partition adopted in prior work. For food-domain adaptation,
the training portion is further divided into training and
validation sets at a ratio of 9:1.

\paragraph{Implementation Details.}
The VNE is trained for 150 epochs with a batch size of 8
using Adam and cosine-annealing learning-rate scheduling.
The pretrained encoders and the remaining trainable modules
use learning rates of $1\times10^{-5}$ and
$1\times10^{-4}$, respectively.
Qwen3-VL-8B-Instruct is adapted for five epochs using
4-bit QLoRA. The per-device batch size is 1 with gradient
accumulation over 8 steps, resulting in an effective batch
size of 8. We use a learning rate of $2\times10^{-5}$,
LoRA rank $r=16$, scaling factor $\alpha=32$, and dropout
of 0.05.
% LoRA is applied to all linear layers of the language
% model, while the vision encoder and multimodal aligner are
% frozen. The original and adapted models use the same
% deterministic decoding settings for evaluation. 
% All experiments are conducted on a workstation equipped with NVIDIA 
% RTX 3090 GPU.

\noindent\textbf{Evaluation Metrics.}

\noindent\textbf{1) Quantitative Nutrition Estimation Metrics:}
Following prior work, we evaluate meal-level quantitative
nutrition estimation using percentage mean absolute error
(PMAE). For each nutrition target $t$, PMAE is:
\begin{equation}
\operatorname{PMAE}_{t}
=
100\times
\frac{
\sum_{i=1}^{N}
\left|
\widehat{y}_{i,t}-y_{i,t}
\right|
}{
\sum_{i=1}^{N}y_{i,t}
},
\label{eq:evaluation_pmae}
\end{equation}
where $N$ denotes the number of evaluation samples. The mean
PMAE is computed as the arithmetic mean of the PMAE values
for calories, food mass, fat, carbohydrates, and protein.

\noindent\textbf{2) Ingredient Identification and Portion Estimation Metrics.}
Predicted and annotated ingredient names are normalized and
matched within each dish using a global one-to-one assignment.
A pair is valid under exact matching, a substring match of at
least three characters, or a character-sequence similarity
above 0.75. The assignment first maximizes the number of valid matches
and then the overall name similarity. For each dish, we
compute precision, recall, and F1 based on the matched
ingredients. These metrics are macro-averaged over dishes,
with undefined ratios set to zero.
% The assignment first maximizes the number of
% valid matches and then the overall name similarity.
% % Let $\widehat{\mathcal{A}}_i$ and $\mathcal{A}_i$ denote the
% % predicted and annotated ingredient sets for dish $i$, and let
% % $m_i$ be the number of matched ingredient pairs. The
% % dish-level metrics are:
% % %
% % \begin{equation}
% % P_i=\frac{m_i}{|\widehat{\mathcal{A}}_i|},\qquad
% % R_i=\frac{m_i}{|\mathcal{A}_i|},\qquad
% % F_{1,i}=\frac{2P_iR_i}{P_i+R_i}.
% % \label{eq:ingredient_metrics}
% % \end{equation}
% % %
% Precision, recall, and F1 are macro-averaged over dishes,
% with undefined ratios set to zero.
Portion error is computed
over all matched ingredient pairs:
\begin{equation}
\operatorname{MAE}_{\mathrm{portion}}
=
\frac{1}{K}
\sum_{\ell=1}^{K}
\left|
\widehat{w}_{\ell}-w_{\ell}
\right|,
\label{eq:ingredient_portion_mae}
\end{equation}
where $K$ is the total number of matched ingredient pairs,
and $\widehat{w}_{\ell}$ and $w_{\ell}$ are the predicted
and annotated ingredient masses, respectively. We also report
$K$ as the total matched-ingredient count.

\noindent\textbf{3) Personalized Dietary Analysis Metrics.}
Each report is evaluated along four dimensions.
\noindent\textit{\textbf{i)}} \textit{Information Fidelity.}
This dimension assesses whether the report accurately uses the
supplied nutrition estimates, ingredient portions, and user
profile information without introducing unsupported claims or
fabricated values.
\noindent\textit{\textbf{ii)}} \textit{Nutritional Professionalism}.
This dimension evaluates whether the interpretation of the
meal is reasonable and consistent with general nutrition
principles.
\noindent\textit{\textbf{iii)}} \textit{User Relevance.}
This dimension assesses whether the analysis appropriately
reflects the supplied user profile information, including
dietary restrictions and goals.
\noindent\textit{\textbf{iv)}} \textit{Actionability.}
This dimension evaluates the completeness and practicality of
the next-meal recommendations.

Each dimension is scored from 0 to 5. The four scores are
summed to obtain an overall score ranging from 0 to 20. For
each pipeline, we report the mean score for each dimension
and the mean overall score.

\subsection{Main Results}
\paragraph{Quantitative Nutrition Estimation.}
Table~\ref{tab:vne_results} compares Ours with existing
nutrition estimation methods on Nutrition5k. Ours achieves a
mean PMAE of 16.3\%. Among the single-RGB methods included
in the table, Ours obtains the lowest PMAE for calories, food
mass, fat, carbohydrates, and the overall mean. Compared with
OmniFood8K, Ours reduces the mean PMAE from 16.5\% to
16.3\%, while the protein PMAE increases slightly from
18.4\% to 18.7\%. These results demonstrate that Ours provides
competitive and balanced quantitative nutrition estimates from
a single RGB image without requiring a physical depth sensor.

\begin{table}[t]
\centering
\begingroup
\small
\setlength{\tabcolsep}{2pt}
% \caption{Ingredient identification and portion estimation on
% 503 dishes. Pred. uses VNE-predicted food mass, whereas GT
% uses ground-truth mass as an oracle. 
% % Best results within each
% % mass-input setting are shown in bold.
% }
% \label{tab:ingredient_results}
\renewcommand{\arraystretch}{1.2} % 行间距，默认值为 1.0

\begin{tabular}{@{}lccccc@{}}
\toprule
Model (Mass) & Prec. & Rec. & F1 & Matches & MAE (g) \\
\midrule
Qwen3.7-Plus (Pred.)
& 0.6097 & 0.4812 & 0.4982 & 909 & 22.76 \\
Qwen3-VL-8B (Pred.)
& 0.6344 & 0.5072 & 0.5264 & 981 & 22.00 \\
FDA-MLLM (Pred.)
& \textbf{0.7759}
& \textbf{0.7030}
& \textbf{0.7117}
& \textbf{1,893}
& \textbf{11.17} \\
\midrule
Qwen3-VL-8B (GT)
& 0.6435 & 0.5060 & 0.5281 & 978 & 21.46 \\
FDA-MLLM (GT)
& \textbf{0.7835}
& \textbf{0.7063}
& \textbf{0.7146}
& \textbf{1,879}
& \textbf{10.50} \\
\bottomrule
\end{tabular}
\endgroup
\caption{Ingredient identification and portion estimation on
503 dishes. Pred. uses VNE-predicted food mass, whereas GT
uses ground-truth mass as an oracle. 
% Best results within each
% mass-input setting are shown in bold.
}
\label{tab:ingredient_results}
\end{table}

% \begin{table*}[t]
% \centering
% \caption{Paired expert evaluation of 100 personalized dietary
% analyses generated from 50 common cases. Dimension scores
% range from 1 to 5, and the overall score ranges from 4 to 20.
% Values are reported as mean $\pm$ standard deviation.}
% \label{tab:expert_results}
% \begin{tabular}{@{}lccccc@{}}
% \toprule
% Model
% & Fidelity/Consistency
% & Professionalism/Safety
% & Personalization
% & Actionability/Clarity
% & Overall \\
% \midrule
% Qwen3-VL-8B pipeline
% & -- & -- & -- & -- & -- \\
% FDA-MLLM pipeline
% & -- & -- & -- & -- & -- \\
% \bottomrule
% \end{tabular}
% \end{table*}

\paragraph{Ingredient Identification and Portion Estimation Results.}
As shown in Table~\ref{tab:ingredient_results},
FDA-MLLM achieves the best results across all reported
metrics. Relative to its Qwen3-VL-8B backbone, it improves
macro F1 from 0.5264 to 0.7117, increases the number of
matched ingredient pairs from 981 to 1,893, and reduces
portion MAE from 22.00~g to 11.17~g. It also outperforms
Qwen3.7-Plus under the same mass-input setting, supporting
the effectiveness of food-domain adaptation for ingredient
identification and portion estimation.

The ground-truth-mass setting serves as an oracle analysis of
the remaining performance gap caused by mass-estimation
error. Replacing the VNE-predicted mass with ground-truth mass
increases F1 from 0.5264 to 0.5281 for Qwen3-VL-8B
and from 0.7117 to 0.7146 for FDA-MLLM, while reducing
portion MAE from 22.00~g to 21.46~g and from 11.17~g to
10.50~g, respectively. These results indicate that more
accurate mass information can provide additional guidance,
while the VNE prediction already achieves performance close
to that obtained with exact mass in the complete pipeline.

\begin{table}[t]
\centering
\begingroup
\small
\setlength{\tabcolsep}{7.5pt}
\renewcommand{\arraystretch}{1.2}

\begin{tabular}{@{}lccccc@{}}
\toprule
Model & Fid. & Prof. & Rel. & Act. & Overall \\
\midrule
Qwen3-VL-8B
& 4.50
& 4.20
& 4.12
& 4.22
& 17.04 \\
FDA-MLLM
& \textbf{5.00}
& \textbf{4.40}
& \textbf{4.24}
& \textbf{4.30}
& \textbf{17.94} \\
\bottomrule
\end{tabular}

\endgroup
\caption{Mean consensus expert scores for the reports generated
by each pipeline on the sampled evaluation cases. Dimension
scores range from 0 to 5, and the overall score ranges from
0 to 20.}
\label{tab:expert_results}
\end{table}

\paragraph{Expert Evaluation of Personalized Dietary Analyses.}

% We randomly sample 50 cases from the evaluation set. The Qwen3-VL-8B-Instruct pipeline and FDA-MLLM each
% generate one report for every case, resulting in 100 reports.
% Both pipelines use the same case-level inputs and generation
% protocol, while retaining their respective fixed stage-one
% ingredient--portion outputs. The reports are anonymized,
% randomly shuffled, and jointly assessed by two nutrition
% experts, who discuss each case and assign a consensus score.
We randomly sampled 50 cases from the evaluation set. For each
selected case, the Qwen3-VL-8B-Instruct pipeline and FDA-MLLM each
generated one report, resulting in 100 reports. Both pipelines used the same case-level inputs and generation protocol while retaining their respective fixed stage-one ingredient and portion outputs. The reports were anonymized, randomly shuffled, and first
rated independently by two nutrition experts with recognized
professional certifications in nutrition and practical experience in
dietary assessment. The experts then discussed their ratings
to reach consensus, and only the final consensus scores were
retained.
% The reports were anonymized, randomly shuffled, and jointly
% evaluated by two nutrition experts holding recognized
% professional certifications in nutrition and with practical
% experience in dietary assessment. 
The evaluation involved
approximately 72 hours of combined expert review, including
detailed case-by-case discussion and consensus scoring.

As shown in Table~\ref{tab:expert_results}, FDA-MLLM
achieves higher mean scores across all four dimensions,
increasing the overall score from 17.04 to 17.94. The
corresponding normalized score rises from 85.2\% to 89.7\%,
representing a gain of 4.5 percentage points. In addition,
the standard deviation of the per-report overall scores
decreases from 2.01 to 1.50, indicating less variation and
more consistent report quality across the sampled cases. Information
fidelity increases from 4.50 to 5.00, while nutritional
professionalism improves from 4.20 to 4.40. In terms of
personalized dietary analysis, user relevance increases from
4.12 to 4.24 and actionability from 4.22 to 4.30. These gains
suggest that FDA-MLLM better aligns its analyses with
individual user needs and provides more practical and complete
next-meal recommendations. Overall, the results indicate that food-domain adaptation improves not only the reliability and professionalism of the
generated reports, but also their personalized and practical
value.

\begin{figure}[t]
    \centering
    \includegraphics[width=1\columnwidth]{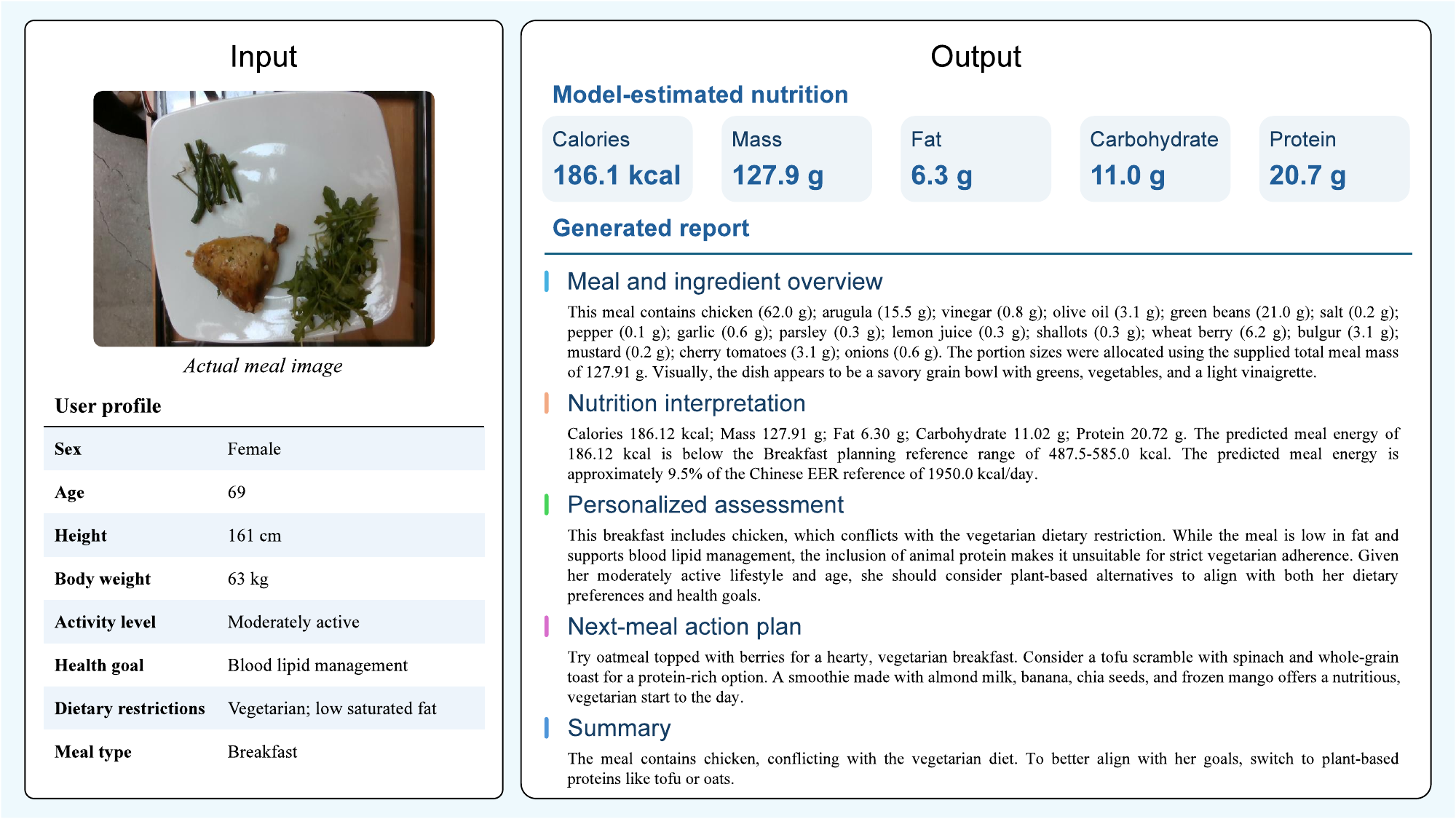}
    \caption{A representative case generated by NutriMind. 
    % Given a food image and user profile, the framework predicts nutritional values and ingredient portions, and generates a personalized dietary analysis grounded in the quantitative estimates.
    }
    \label{fig:case_study}
\end{figure}
\noindent\textbf{Case Study.} Fig.~\ref{fig:case_study} illustrates a representative case of
NutriMind. Given a single RGB image of a meal and user profile
information, the framework produces quantitative nutrition estimates
and a personalized dietary analysis. The example highlights how the estimated meal information is interpreted according to the user's dietary restrictions and goals rather than presented as isolated numerical predictions.
% Fig.~\ref{fig:case_study} illustrates the user-facing workflow of
% NutriMind, from submitting a meal image and user profile information to
% receiving a personalized dietary analysis report.

% Fig.~\ref{fig:case_study} illustrates how NutriMind combines predicted nutrition, ingredient portions, and user information to generate a quantitatively grounded personalized dietary analysis.
% Fig.~\ref{fig:case_study} shows how NutriMind transforms a
% single food image and user profile into quantitative nutrition
% estimates and a grounded personalized dietary report.

\section{Conclusion}
% We presented NutriMind, a structured framework for personalized dietary analysis grounded by quantitative nutrition estimates. The VNE combines appearance and monocularly estimated depth through CDHF and predicts meal mass, calories, fat, carbohydrate, and protein in parallel. A food-domain-adapted MLLM then uses the predicted mass to generate ingredient-level portions and transforms the resulting structured evidence together with user profile information into a personalized dietary analysis. On Nutrition5k, the VNE achieves competitive nutrition estimation, while food-domain adaptation improves ingredient F1  and reduces matched-ingredient portion MAE. The final paired expert evaluation will quantify the fidelity, safety, personalization, and actionability of the generated reports. 
% Current limitations include evaluation on a single nutrition benchmark, reliance on relative monocular depth, string-based ingredient matching, simulated profiles, and assessment by one nutrition expert. Future work will study broader cuisines and real user profiles, stronger ingredient matching, and evaluation by multiple experts.

We presented NutriMind, a structured framework for personalized dietary analysis grounded in quantitative nutrition estimates. The proposed VNE integrates food appearance with monocularly estimated depth through CDHF to jointly predict meal mass, calories, fat, carbohydrates, and protein. A food-domain-adapted MLLM then uses the predicted mass to infer ingredient-level portions and combines this structured evidence with user profile information to generate personalized dietary analyses. Experiments on Nutrition5k demonstrate competitive nutrition estimation performance, while food-domain adaptation substantially improves ingredient identification and portion estimation. Paired expert evaluation further supports the fidelity and overall quality of the generated reports.
% Paired expert evaluation further supports the fidelity and personalization of the generated reports.
% A food-domain-adapted MLLM then uses the predicted mass to infer ingredient-level portions and combines this structured evidence with user profile information to generate personalized dietary analyses. 

% A food-domain-adapted multimodal large language model (FDA-MLLM), guided by the meal image and VNE-predicted food mass, performs ingredient identification and portion estimation to produce a structured ingredient and portion representation. This representation is then combined with the five nutrition estimates and user profile information to generate personalized dietary analysis according to the user's individual needs and goals.
% \bibliography{aaai2027}
\begin{small}
\bibliography{aaai2027}
\end{small}

% ==================== Supplementary Material ====================
\twocolumn[\begin{center}\Large\bfseries Supplementary Material for NutriMind\end{center}\medskip]

\section{Visual Nutrition Estimator}
\subsection{Monocular Depth Generation and Preprocessing}
We use the overhead RGB images of Nutrition5k~\citep{thames2021nutrition5k} for both quantitative nutrition estimation and ingredient identification. For each RGB image, we employ the ViT-L variant of Depth Anything V2 with an inference input size of 518 to generate a relative depth map. We apply min--max normalization to each depth map independently and map the normalized values to the 8-bit range. We then use the \texttt{Spectral\_r} colormap to obtain a three-channel depth representation.

Both the RGB image and the depth representation are resized to $384\times384$ and converted to tensors. Each channel is normalized using the ImageNet mean $(0.485,0.456,0.406)$ and standard deviation $(0.229,0.224,0.225)$. No additional stochastic data augmentation is applied.

% Since the depth values are normalized separately for each image, they do not directly specify the physical dimensions of the food. The relative depth representation provides complementary information about food contours, surface variation, and spatial layout. The VNE learns to estimate total food mass from the annotated mass of each meal without explicitly reconstructing the food volume.
The normalized depth map provides cues about food contours, surface variation, and spatial layout but lacks absolute scale. We use meal-level mass annotations to supervise total food mass estimation without explicitly reconstructing food volume.

% \subsection{Feature Extraction and Fusion}
% The VNE adopts the two visual encoders, Scale-Shift Residual Adapter (SSRA), and five multi-scale regression heads of OmniFood8K~\citep{yu2026omnifood8k}. We initialize the RGB encoder with the Swin-Base checkpoint pretrained on ImageNet-22K at a resolution of $384\times384$. The channel dimensions of its four feature stages are 128, 256, 512, and 1,024, respectively.

% For the depth branch, SSRA refines the estimated depth representation using a learnable scale and shift together with a convolutional residual. We feed the refined representation into a pretrained ConvNeXt-Small encoder with 96, 192, 384, and 768 channels at the four stages. Before fusion, we project the RGB features to the corresponding depth-channel dimensions.

% OmniFood8K applies frequency-domain fusion at the first two stages and concatenates the features at the last two stages. CDHF replaces these operations with shallow channel-decoupled fusion and deep depth-guided fusion, respectively. The five regression heads receive the fused features from all four stages and predict the five nutrition targets in parallel.
\subsection{VNE Architecture and Initialization}
We retain the two encoders, Scale-Shift Residual Adapter (SSRA), and five regression heads of OmniFood8K~\citep{yu2026omnifood8k}. The RGB branch employs a Swin Transformer~\citep{liu2021swin},
initialized from the publicly released Swin-Base checkpoint pretrained
on ImageNet-22K at 384-pixel resolution. Its four feature stages have
channel dimensions $[128,256,512,1024]$. The depth branch employs ConvNeXt-Small~\citep{liu2022convnet},
initialized from the corresponding publicly released pretrained
checkpoint, with four-stage channel dimensions $[96,192,384,768]$. The pretrained weights for both encoders are obtained from the official
releases of the corresponding models. Before fusion, the RGB features
are projected to the corresponding depth-channel dimensions.

CDHF operates at all four feature stages. At stages 1--2, the RGB and
depth features are split along the channel dimension. One subset is
used for bidirectional cross-modal rectification, while the other uses
depth-guided channel gating to recalibrate the RGB features. At stages
3--4, the depth features are used to generate RGB channel gates,
together with a learnable channel-wise RGB residual pathway. The fused
representations from the four stages are then provided to five
independent multi-scale regression heads, which predict Calories, Mass,
Fat, Carbohydrate, and Protein in parallel.

\subsection{Multi-Task Optimization and Checkpoint Selection}
% We train the VNE for 150 epochs with a batch size of 8 and a random seed of 42. We use Adam with $\beta_1=0.9$, $\beta_2=0.999$, and $\epsilon=10^{-8}$. Both pretrained encoders use a learning rate of $10^{-5}$ and a weight decay of $10^{-4}$. We set the learning rate to $10^{-4}$ for CDHF, SSRA, and the five regression heads. The weight decay is $10^{-5}$ for CDHF and zero for SSRA and the regression heads.

% We use cosine annealing with $T_{\max}=100$ and a minimum learning rate of $2\times10^{-6}$. No learning-rate warm-up is applied. The task multipliers follow a separate schedule.

% In Eq.~\eqref{eq:vne_objective}, the dynamic task weights $k_t$ are updated with a smoothing coefficient of 0.3. The multipliers $r_t(e)$ remain at 1 during the first 10 epochs and are then adjusted linearly over the next 30 epochs. Their final values are 1.07, 1.00, 1.10, 1.03, and 1.10 for calories, total food mass, fat, carbohydrate, and protein, respectively.

% The VNE and OmniFood8K use the same checkpoint-selection criterion. We select the checkpoint with the lowest sum of the five PMAE values on the Nutrition5k test split. The VNE results in Table~\ref{tab:vne_results} are obtained at epoch 132 on the same split.
Following OmniFood8K, we use normalized absolute errors and dynamic task weights $k_t$ in Eqs.~\eqref{eq:vne_task_loss} and~\eqref{eq:vne_objective}. The dynamic task-weight update uses a smoothing coefficient of 0.3. The additional task multipliers $r_t(e)$ remain at 1 during the first 10 epochs and are then linearly ramped to their target values over the following 30 epochs. The final values for calories, total food mass, fat, carbohydrate, and protein are $[1.07,1.00,1.10,1.03,1.10]$, respectively.

We train the VNE for 150 epochs with a batch size of 8 and a random seed of 42. We use Adam with $\beta_1=0.9$, $\beta_2=0.999$, and $\epsilon=10^{-8}$. The initial learning rates are $10^{-5}$ for both encoders and $10^{-4}$ for CDHF, SSRA, and the regression heads. We set weight decay to $10^{-4}$ for the encoders, $10^{-5}$ for CDHF, and zero for SSRA and the regression heads. We use cosine annealing with $T_{\max}=100$ and a minimum learning rate of $2\times10^{-6}$ without learning-rate warm-up.

Nutrition5k provides train/test splits but no validation set. To maintain comparability with previous studies, VNE used the same evaluation and checkpoint-selection protocol. We select the checkpoint with the lowest sum of the five PMAE values on the Nutrition5k test split.

% \subsection{Ablation Study of CDHF}
% We first introduce channel-decoupled fusion at the two shallow stages. We then incorporate depth-guided gating and the learnable RGB residual at the two deeper stages. Finally, we apply the task multipliers described above.

% \begin{table}[htbp]
% \centering\small
% \begin{tabular*}{\columnwidth}{@{\extracolsep{\fill}}lr@{}}
% \toprule
% Configuration & Mean PMAE (\%) \\
% \midrule
% Shallow channel-decoupled fusion & 16.6 \\
% \quad + Deep gating and RGB residual & 16.5 \\
% \quad + Task reweighting & \textbf{16.3} \\
% \bottomrule
% \end{tabular*}
% \caption{Progressive evaluation of feature fusion and task reweighting on Nutrition5k. Each row retains the components of the preceding configuration.}
% \label{tab:revstages}
% \end{table}

% As shown in Table~\ref{tab:revstages}, adding depth-guided gating and the RGB residual reduces the mean PMAE from 16.6\% to 16.5\%. Task reweighting further reduces it to 16.3\%. Since channel splitting determines which features undergo rectification and which undergo gating, we evaluate the shallow fusion module as a whole. The final row reports the combined configuration used in Table~\ref{tab:vne_results}.

\subsection{Ablation Study of CDHF}

To evaluate the effectiveness of CDHF, we conduct a staged ablation study using OmniFood8K~\citep{yu2026omnifood8k} as the baseline under the same data split and training setup. In CDHF, channel splitting, bidirectional cross-modal rectification, depth-guided gating, and the stop-gradient operation are closely coupled. Removing an individual component may alter the feature interactions or gradient propagation paths, making it difficult to isolate its contribution. We therefore progressively introduce shallow channel-decoupled fusion, deep depth-guided fusion, and task reweighting to evaluate the complete configuration.

\begin{table}[htbp]
\centering
\small
\begin{tabular*}{\columnwidth}
{@{\extracolsep{\fill}}lr@{}}
\toprule
Configuration & Mean PMAE (\%) $\downarrow$ \\
\midrule
Shallow channel-decoupled fusion & 16.6 \\
\quad + Deep gating and RGB residual & 16.5 \\
\quad + Task reweighting & \textbf{16.3} \\
\bottomrule
\end{tabular*}
\caption{Staged ablation study of CDHF on Nutrition5k.}
\label{tab:revstages}
\end{table}

As shown in Table~\ref{tab:revstages}, the mean PMAE progressively decreases from 16.6\% to 16.5\% and finally to 16.3\%, supporting the effectiveness of CDHF.

\subsection{Computational Cost}
\begin{table}[htbp]
\centering\small
\setlength{\tabcolsep}{3pt}
\begin{tabular*}{\columnwidth}{@{\extracolsep{\fill}}lrrr@{}}
\toprule
Network & Params (M) & Ops (G) & Time (ms) \\
\midrule
Swin-Base & 86.88 & 47.19 & 21.10 \\
ConvNeXt-Small & 49.46 & 25.57 & 12.03 \\
Full VNE & 253.42 & 134.81 & 49.76 \\
\bottomrule
\end{tabular*}
\caption{Parameter counts, estimated operations, and forward times of the visual encoders and the complete VNE.}
\label{tab:revcost}
\end{table}

% We measure the forward time on an NVIDIA GeForce RTX 3090 with a batch size of 1, FP32 precision, and $384\times384$ inputs. Table~\ref{tab:revcost} reports the two encoders separately. The full VNE includes both encoders, SSRA, CDHF, and the five regression heads. Its forward pass takes 49.76~ms with the RGB and depth representations as inputs. This measurement excludes monocular depth generation.
Table~\ref{tab:revcost} reports the computational cost of each encoder and the full VNE on an NVIDIA GeForce RTX 3090 with a batch size of 1, FP32 precision, and $384\times384$ inputs. A forward pass through both encoders, SSRA, CDHF, and the five regression heads takes 49.76~ms.

\section{Food-Domain-Adapted MLLM}
\subsection{Training and Inference Settings}
\paragraph{Food-Domain Supervision.}
The VNE and FDA-MLLM use the same underlying split of the Nutrition5k overhead RGB images. For food-domain adaptation of Qwen3-VL-8B-Instruct~\citep{bai2025qwen3}, we further divide the training portion into training and validation sets at a ratio of 9:1 using a fixed random seed of 42.

% For each Nutrition5k training example, the model input consists of an RGB food image and an instruction for ingredient identification and portion estimation that includes the ground-truth total food mass $m^{*}$. The supplied mass guides the overall scale of the ingredient portions. The instruction asks the model to use concise lowercase English names and to infer occluded ingredients, sauces, oils, or seasonings only when supported by the image context and common recipe patterns.

% The annotated ingredient names and their corresponding masses appear only in the assistant target and are not included in the model input. The assistant target is represented as a JSON array in which each element contains the fields \texttt{name} and \texttt{weight}, corresponding to the ingredient name and its mass in grams.

For each Nutrition5k training example, the model input consists of an
RGB food image and an ingredient identification and portion estimation
instruction containing the ground-truth total food mass \(m^{*}\).
The annotated ingredient names and their corresponding masses appear
only in the assistant target and are not included in the model input.
The assistant target is represented as a JSON array in which each
element contains the fields \texttt{name} and \texttt{weight},
corresponding to the ingredient name and its mass in grams. For
example, the required output structure is

% \begin{quote}
% \small
% \texttt{[{"name":"grilled chicken","weight":85.0},}\\
% \texttt{\ \{"name":"rice","weight":110.0\}]}
% \end{quote}

\begin{flushleft}
\small\ttfamily
[\{"name":"grilled~chicken","weight":85.0\},\\
\ \{"name":"rice","weight":110.0\}]
\end{flushleft}

The instruction requires concise lowercase English ingredient names
and permits the inference of occluded ingredients, sauces, oils, or
seasonings only when they are reasonably supported by the image
context and common recipe patterns. The supplied total food mass is
embedded in the instruction to condition the overall scale of
ingredient-level portion estimates.

\paragraph{QLoRA Training.}
We apply LoRA to all linear layers of the language model, while the vision encoder and multimodal aligner remain frozen. We set the LoRA rank to 16, the scaling parameter $\alpha$ to 32, and the dropout rate to 0.05. We use 4-bit NF4 with double quantization, BF16 computation, and gradient checkpointing.

We train for five epochs with an effective batch size of 8 using fused AdamW with a learning rate of $2\times10^{-5}$ and a weight decay of 0.1. We use a cosine learning-rate schedule without warm-up. We evaluate the model every 50 steps and select the checkpoint with the lowest validation loss (step 1,450).

\paragraph{Inference and Output Processing.}
At inference, the VNE prediction replaces the ground-truth total food mass in the instruction. For each mass source in Table~\ref{tab:ingredient_results}, Qwen3-VL-8B and FDA-MLLM receive the same image, instruction, and total mass. We set the temperature to 0 and the maximum number of generated tokens to 768.

We normalize ingredient names, discard invalid entries, and merge duplicate ingredients by summing their masses. If a response cannot be parsed, we treat it as an empty prediction and retain the dish in the evaluation.

\subsection{Effect of Total Food Mass on Portion Estimation}
We fix the FDA-MLLM checkpoint and RGB images and vary only the mass input. Shuffling assigns each image another dish's predicted mass while preserving the distribution of mass values.

\begin{table}[htbp]
\centering\small
\setlength{\tabcolsep}{2pt}
\begin{tabular*}{\columnwidth}{@{\extracolsep{\fill}}lrr@{}}
\toprule
Mass input & Ingredient F1 & Portion MAE (g) \\
\midrule
None (image only) & \textbf{0.7324} & 17.83 \\
Shuffled prediction & 0.6962 & 35.68 \\
VNE prediction & 0.7117 & 11.17 \\
Ground truth & 0.7146 & \textbf{10.50} \\
\bottomrule
\end{tabular*}
\caption{Effect of mass guidance on FDA-MLLM. Portion MAE uses the ingredients matched in each setting.}
\label{tab:revmass}
\end{table}

As shown in Table~\ref{tab:revmass}, FDA-MLLM achieves a slightly higher ingredient F1 without mass guidance (0.7324) than with the VNE-predicted mass (0.7117). Without mass conditioning, the quantitative constraint on the sum of ingredient portions is relaxed, which may allow the model to predict more ingredients. This potentially increases the coverage of ground-truth ingredients, leading to higher recall and a slight improvement in F1.

However, providing the predicted mass substantially reduces portion MAE from 17.83 to 11.17~g. To further assess the effect of mass guidance, we compare portion estimates on the same 1,669 ingredient instances matched in both settings.

\begin{table}[htbp]
\centering
\small
\begin{tabular*}{\columnwidth}
{@{\extracolsep{\fill}}lr@{}}
\toprule
FDA-MLLM input & Portion MAE (g) $\downarrow$ \\
\midrule
Image only & 20.23 \\
Image and VNE-predicted mass & \textbf{11.87} \\
\bottomrule
\end{tabular*}
\caption{Portion estimation on 1,669 commonly matched ingredient instances.}
\label{tab:mass_shared}
\end{table}

As shown in Table~\ref{tab:mass_shared}, the predicted mass reduces portion MAE from 20.23 to 11.87~g (95\% CI for the reduction: $[6.65,10.35]$~g). Moreover, shuffling the predicted masses increases portion MAE to 35.68~g, further supporting the effectiveness of meal-specific mass guidance for portion estimation.

\subsection{Evaluation under Different Matching Criteria}

To further evaluate the effectiveness of food-domain adaptation, we compare Qwen3-VL-8B and FDA-MLLM under two ingredient matching criteria. Both models receive the same RGB images and VNE-predicted food masses. In addition to the original matching criterion used in Table~\ref{tab:ingredient_results}, we adopt a stricter criterion that requires an exact match between normalized ingredient names.

Since portion MAE is computed only over successfully matched ingredients, it does not account for missed or extra ingredients. We therefore introduce the whole-meal ingredient mass error $E_{\rm dish}$ to jointly evaluate portion estimation errors and ingredient identification errors.

\begin{equation}
\begin{aligned}
E_{\rm dish}=\frac{1}{N}\sum_{i=1}^{N}\bigg[
&\sum_{(p,g)\in M_i}|\hat m_p-m_g|\\
&+\sum_{g\in U_{i,G}}m_g
+\sum_{p\in U_{i,P}}\hat m_p\bigg].
\end{aligned}
\label{eq:revdish}
\end{equation}
Here, $N$ denotes the number of evaluated dishes, $M_i$ denotes the set of matched ingredient pairs for dish $i$, and $U_{i,G}$ and $U_{i,P}$ denote the sets of missed and extra ingredients, respectively. Each missed ingredient contributes its ground-truth mass $m_g$, while each extra ingredient contributes its predicted mass $\hat m_p$.

\begin{table}[htbp]
\centering
\small
\setlength{\tabcolsep}{2pt}
\begin{tabular*}{\columnwidth}
{@{\extracolsep{\fill}}llrrr@{}}
\toprule
Matching & Model & F1 $\uparrow$ & MAE (g) $\downarrow$
& $E_{\rm dish}$ $\downarrow$ \\
\midrule
Original & Qwen3-VL-8B & 0.5264 & 22.00 & 203.17 \\
& FDA-MLLM & \textbf{0.7117} & \textbf{11.17}
& \textbf{129.80} \\
\midrule
Exact & Qwen3-VL-8B & 0.3214 & 19.58 & 269.25 \\
& FDA-MLLM & \textbf{0.6663} & \textbf{10.59}
& \textbf{151.30} \\
\bottomrule
\end{tabular*}
\caption{Ingredient identification and portion estimation under different matching criteria.
$E_{\rm dish}$ is measured in grams per dish.}
\label{tab:revcommon}
\end{table}

As shown in Table~\ref{tab:revcommon}, FDA-MLLM consistently outperforms Qwen3-VL-8B across all three metrics under both matching criteria. Although exact matching reduces the F1 scores of both models, FDA-MLLM maintains a substantial advantage over Qwen3-VL-8B (0.6663 vs.\ 0.3214). Moreover, FDA-MLLM reduces $E_{\rm dish}$ from 203.17 to 129.80~g under the original matching criterion and from 269.25 to 151.30~g under exact matching.

Since the two models may identify different ingredients, we further compare their portion estimates on the same ground-truth ingredient instances matched by both models.

\begin{table}[htbp]
\centering
\small
\begin{tabular*}{\columnwidth}
{@{\extracolsep{\fill}}lrr@{}}
\toprule
Matching criterion & Original & Exact \\
\midrule
Common ingredient instances & 825 & 475 \\
\midrule
Qwen3-VL-8B MAE (g) & 22.58 & 20.68 \\
FDA-MLLM MAE (g) & \textbf{16.14} & \textbf{16.21} \\
\bottomrule
\end{tabular*}
\caption{Portion estimation on ingredient instances matched by both models.}
\label{tab:revpaired}
\end{table}

As shown in Table~\ref{tab:revpaired}, FDA-MLLM reduces portion MAE from 22.58 to 16.14~g on 825 commonly matched ingredient instances under the original criterion and from 20.68 to 16.21~g on 475 instances under exact matching. The corresponding 95\% confidence intervals for the MAE reductions are $[4.95,7.93]$~g and $[2.80,6.13]$~g, respectively. These results further demonstrate the effectiveness of food-domain adaptation in improving both ingredient identification and portion estimation across different matching criteria.

\section{Personalized Dietary Analysis and Expert Evaluation}
\subsection{Personalized Dietary Analysis Generation}
% We use the same FDA-MLLM checkpoint (step 1,450) for ingredient identification, portion estimation, and personalized dietary analysis. Food-domain adaptation uses only ingredient names and portions as supervision. We generate each report in a separate zero-shot inference call without report-level fine-tuning.

% The food image is not provided again at this stage. The text input comprises the five VNE predictions (calories, total food mass, fat, carbohydrate, and protein), the predicted ingredient names and portions, and the user profile. No external retrieval system or nutrition database is used during report generation. For the initial report, we set the temperature to 0, the maximum generation length to 1,200 tokens, and the repetition penalty to 1.08.

Personalized dietary analysis is generated through a separate
inference call using the same fixed FDA-MLLM checkpoint as that used
for ingredient identification and portion estimation. The food image
is not provided again at this stage. The text-based generation context
consists of the five VNE predictions for Calories, Mass, Fat,
Carbohydrate, and Protein, the predicted ingredient names and portions,
and the user profile information.

The generated report is organized into five sections: meal overview, nutrition interpretation, personalized assessment, action plan, and summary. Personalized assessment relates the estimated nutrition and ingredient composition to the user's goals, activity information,
dietary preferences, allergies, restrictions, and other profile
statements. Action plan provides concrete dietary adjustments and
next-meal recommendations.

The final experiments use the same FDA-MLLM
\texttt{checkpoint-1450} as that used for ingredient identification
and portion estimation. Report generation uses deterministic
inference, with a temperature of 0, a maximum generation length of
1,200 tokens, and a repetition penalty of 1.08.

% The report consists of five sections covering the meal overview, nutrition interpretation, personalized assessment, action plan, and summary. The personalized assessment relates the estimated nutrient values and ingredient portions to the user's goals, activity level, dietary preferences, allergies, and restrictions. The action plan provides concrete dietary adjustments and next-meal recommendations.

\subsection{Energy References and Report Consistency}
\paragraph{Energy References.}
We determine the daily estimated energy requirement (EER) from the adult reference table in WS/T 578.1--2017 according to age, sex, and physical activity level. We use 25--30\%, 30--40\%, and 30--35\% of the daily EER as reference ranges for breakfast, lunch, and dinner, respectively. We assign no fixed range to morning or afternoon snacks. We estimate resting energy expenditure separately using the Mifflin--St Jeor equation.

\paragraph{Report Consistency Checking.}
A rule-based validator checks the structural completeness of the report and its consistency with the supplied nutrition estimates, ingredient portions, and user profile information. The validation procedure also checks compliance with allergies and dietary restrictions and identifies unsupported diagnoses or laboratory values.

If a required check fails or a predefined quality warning is triggered, we prompt the same model to revise the report and validate the revised output. We allow a second correction if no candidate passes all required checks. We select a report that passes these checks or record a failure if no such report is available. In a separate runtime evaluation on an NVIDIA GeForce RTX 3090, the full pipeline takes an average of 3.3 minutes per completed case, including validation and any corrections.

\subsection{Expert Evaluation Protocol}
\paragraph{Meal Cases and User Profiles.}
The formal expert evaluation follows a paired design. A total of
50 meal cases are selected from the evaluation set using a fixed random
seed of 42 and are paired with simulated user profiles. The user
profiles are constructed from 20 predefined templates containing
information such as sex, age, height, weight, activity level, dietary
goals, dietary restrictions, and other profile statements relevant to
personalized dietary analysis.

The 50 evaluation cases cover five age groups:
\[
18\text{--}29,\quad
30\text{--}44,\quad
45\text{--}59,\quad
60\text{--}74,\quad
75+,
\]
with 10 cases in each group. The five meal types, Breakfast,
Morning Snack, Lunch, Afternoon Snack, and Dinner, are also represented
by 10 cases each.

For each of the 50 selected cases, the Qwen3-VL-8B-Instruct pipeline
and FDA-MLLM pipeline each generate one personalized dietary analysis.
Thus, each pipeline produces 50 reports, yielding 100 reports in total
for expert evaluation. Both pipelines are evaluated on the same meal case, VNE predictions,
user profile, and meal type and follow the same report-generation
protocol, while retaining their respective fixed ingredient
identification and portion estimation outputs.

Before expert evaluation, model-source information is concealed and
the 100 reports are randomly shuffled. The reports are jointly
evaluated by two nutrition experts holding recognized professional
qualifications in nutrition and with practical experience in dietary
assessment. The evaluation involves approximately 72 hours of
combined expert review, including detailed case-by-case assessment,
discussion, and consensus scoring. For each report, the two experts first assign scores independently
and then discuss their ratings to reach a consensus. The initial individual scores are not retained, and
the final analysis uses only the consensus scores.

\paragraph{Scoring Criteria.}
Each report is evaluated along four dimensions.

\noindent\textit{\textbf{i)}} \textit{Information Fidelity.}
This dimension assesses whether the report accurately uses the
supplied nutrition estimates, ingredient portions, and user
profile information without introducing unsupported claims or
fabricated values.

\noindent\textit{\textbf{ii)}} \textit{Nutritional Professionalism.}
This dimension evaluates whether the interpretation of the
meal is reasonable and consistent with general nutrition
principles.

\noindent\textit{\textbf{iii)}} \textit{User Relevance.}
This dimension assesses whether the analysis appropriately
reflects the supplied user profile information, including
dietary restrictions and goals.

\noindent\textit{\textbf{iv)}} \textit{Actionability.}
This dimension evaluates the completeness and practicality of
the next-meal recommendations.

Each dimension is scored from 0 to 5. Scores of 5, 4, and 3 indicate no issue, a minor issue, and a notable issue, respectively. Scores of 0--2 indicate severe issues. The four scores are
summed to obtain an overall score ranging from 0 to 20. For
each pipeline, we report the mean score for each dimension
and the mean overall score. Because the formal evaluation uses
consensus ratings reached through discussion between the two
experts, inter-rater agreement is not separately computed.

\subsection{Paired Analysis of Expert Scores}
Across 50 paired cases, FDA-MLLM achieves a higher mean
overall score than Qwen3-VL-8B (17.94 vs.\ 17.04), with
a mean paired improvement of 0.90 points (95\% CI
$[0.31,1.49]$). These expert evaluation results further
support the reliability and personalization of the dietary
analysis reports generated by NutriMind.

\end{document}